\pdfoutput=1
\documentclass[11pt]{article}

\usepackage[final]{acl}

\usepackage{times}
\usepackage{latexsym}

\usepackage[T1]{fontenc}

\usepackage[utf8]{inputenc}

\usepackage{microtype}

\usepackage{inconsolata}

\usepackage{caption}
\usepackage{subcaption}
\usepackage{subcaption}
\usepackage{graphicx}
\usepackage{amsmath}
\usepackage{placeins}
\usepackage{float}

\usepackage{booktabs}
\usepackage{tabularx}

\usepackage{amssymb}

\usepackage{gb4e}
\noautomath

\usepackage{soul}

\newcolumntype{L}{>{\raggedright\arraybackslash}X}

\title{Clustering Analysis for Error Detection in \\
Named Entity Recognition Datasets}

\author{
  Matthew Flynn \and
  Timothy Obiso \and
  Sam Newman\thanks{Independent researcher. Work completed while at Brandeis University.} \and
  Constantine Lignos\\
  Michtom School of Computer Science, Brandeis University\\
  \texttt{\{matthewflynn,timothyobiso,lignos\}@brandeis.edu}\\
  \texttt{snewman.aa@gmail.com}
}

\begin{document}

\maketitle

\begin{abstract}
This paper introduces a method for the automatic detection of annotation errors and corrections in named entity recognition datasets using a novel two-stage dimension reduction of dense sentence embeddings. We first find the top-$n$ principal components of an embedding and then use UMAP for second-stage, non-linear dimension reduction and clustering using different distance metrics. We analyze these entity-type clusters using silhouette scores to flag outlier mentions for correction. Using the corrections in the CoNLL\# dataset as a benchmark, all of the top-five outliers needed correction, as did seven of the top-10. This approach also identified 32 of the top-50 outlier mentions that are corrections. This method offers a relatively low-effort way to leverage text embeddings and dimension reduction to identify likely annotation errors. We release related code and data at \url{https://github.com/bltlab/clustering-for-ner}.
\end{abstract}

\section{Introduction}

Evaluating the quality of named entity recognition (NER) datasets is a labor-intensive process that requires multiple types of expertise. Adjudicators must check whether annotations are correct, whether an entity type forms a coherent category, and even whether the ontology's categories form semantically coherent groupings. This requires language fluency and, in many cases, domain expertise. Evaluating quality for a single dataset is feasible for a single language, but no single reviewer can assess and standardize across large, multilingual datasets. Thorough manual review becomes impractical.

We propose using silhouette scores on dimension-reduced sentence embeddings to automate the review and evaluation of NER datasets and their labels during the adjudication process or as post-hoc correction. The core intuition is that mentions of the same type should cluster closer together in embedding space. In these cases, the silhouette scores will be high; outlier mentions will have low or negative silhouette scores. These scores provide a quantitative signal for reviewers to determine edge cases or annotation errors. Silhouette scores act as an analogue for semantic coherence and can speak to how well the defined labels capture the natural semantic groups present in the data. This process can also highlight difficult cases, as a correct location mention that clusters near a person mention may reveal oddities in the annotation guidelines that may confuse annotators or systems.

Our approach uses principal component analysis \citep[PCA,][]{hotelling1933analysis} to first identify the top-\textit{n} principal components of a sentence embedding. We then apply uniform manifold approximation and projection \citep[UMAP,][]{mcinnes2020umapuniformmanifoldapproximation} to project the principal components into entity-type clusters using a variety of distance metrics, including Euclidean, Chebyshev \citep{HAN201239}, and Canberra \citep{lance1966computer}, among others, as well as the Bray-Curtis dissimilarity \citep{RICOTTA2017201}. We compute the silhouette scores on the entity-type clusters formed by this dimension reduction pipeline and evaluate the scores to find and analyze the top-\textit{k} outlier mentions.

We validate this approach with the CoNLL-03 English test set \citep{tjong-kim-sang-de-meulder-2003-introduction} and compare outliers against corrections made in CoNLL\# \citep{rueda-etal-2024-conll}. We show that examining the top-10 outliers in the original test set reliably identifies mentions that were later corrected. We also analyze the entity-type clusters formed by the corrected test set and demonstrate that the top-50 outliers can also reliably identify mentions that had been corrected.

Our main contributions are as follows.
We propose methods for analyzing clusters and outliers of dimension-reduced sentence embeddings for named entity mentions using silhouette scores.
We apply these methods on the CoNLL-03 English benchmark dataset using a variety of embedding models.
Finally, we introduce \texttt{nercluster}, a command-line utility to facilitate the application and extension of these methods to further datasets and tasks.

\section{Related Work}

There has long been interest in evaluating the quality of datasets in NLP, as some rate of annotation errors is expected and generally accepted. Various methods and approaches to identifying and correcting such mistakes have included manual, semi-automated, and automated approaches. \citet{detection-of-annotation-errors-in-corpora} provides an earlier review of such methods.

With the named entity recognition task, much work has focused on the enduring and popular CoNLL-03 English benchmark dataset to identify errors in annotation. Such work has been applied to the test set specifically \citep{stanislawek-etal-2019-named,wang-etal-2019-crossweigh,rueda-etal-2024-conll}, or the entire dataset \citep{reiss-etal-2020-identifying,muthuraman-etal-2021-data,rucker2023CleanCoNLLNearlyNoisefree}. These efforts have produced and released corrected versions of the CoNLL-03 English test set, such as ReCoNLL \citep{fu_rethinking_2020} and CoNLL\# \citep{rueda-etal-2024-conll}.

As the CoNLL-03 data is from the 1996 Reuters Corpus \citep{reuters-corpus-volume-1}, there are other concerns about how this publicly available newswire data may impact the performance of large, modern models that are trained on similar, and potentially the same, data. To evaluate this, the CoNLL++ dataset \citep{liu-ritter-2023-conll} uses the CoNLL-03 annotation guidelines to create a modern version of the dataset using newswire data from 2020. This enables evaluation of how generations of state-of-the-art CoNLL models perform and generalize to modern data of the same domain and format. These authors also release an updated test set of CoNLL-03 English that removes the tabular, ticker-style data, such as sports scores, from the original.

Another popular dataset that has been reviewed is OntoNotes 5.0 \citep{weischedel_ralph_ontonotes_2013}, which contains 18 different entity types in comparison to the four of CoNLL-03. \citet{berniercolborne2024annotationerrorsnerstudy} review and correct close to 10\% of its sentences and observe that these corrections improve performance of models by an average of 1.23 F1 points, and they note an even larger improvement of more than 10 F1 points for certain entity types.

Related error analyses exist for non-English datasets, such as Uyghur \citep{abudukelimu-etal-2018-error}, Japanese \citep{Ichihara2015ErrorAO}, and Hindi \citep{saha_hindi_2009}.

\section{Methodology}

We implemented an end-to-end pipeline to generate and evaluate clusters for CoNLL-formatted NER datasets. This includes loading and validating the data, generating embeddings, performing dimension reduction, plotting, and reporting.

\subsection{Dataset}

As prior work shows, the dataset from the CoNLL-03 shared task has proven popular over generations of models as a benchmark, and it has been a focus for analysis of annotation errors. The CoNLL-03 ontology consists of the Person (``PER''), Location (``LOC''), Organization (``ORG''), and Miscellaneous (``MISC'') entity types, uses BIO encoding \citep{ramshaw-marcus-1995-text}, and derives its text from the newswire domain \citep{reuters-corpus-volume-1}. We analyze the outliers identified in both the original English test set and in the corrected CoNLL\# test set, which was chosen as it follows the original annotation guidelines when making corrections. Entity type counts for the mentions included in the CoNLL\# test set are given in Table \ref{tab:conll-sharp-counts}.

As CoNLL\# also corrects sentence boundaries that were incorrectly split in the original English test set, it was necessary to align the original version to the corrected test set to ensure the correct mapping of mentions across datasets for analysis. This includes correcting mentions that were split across the original sentence boundaries.

\begin{table}[t]
    \small
    \centering
    \begin{tabular}{lr}
        \toprule
        \textbf{Entity Type} & \textbf{Count} \\
        \midrule
        LOC       & 1633 \\
        MISC      & 754 \\
        ORG       & 1701 \\
        PER       & 1594 \\
        \bottomrule
    \end{tabular}
    \caption{Counts of mentions for each entity type in the corrected CoNLL\# English test set}
    \label{tab:conll-sharp-counts}
\end{table}

\subsection{Loading and Validating Data}

To ensure data integrity and consistency, all data was loaded and validated using SeqScore \citep{palen-michel-etal-2021-seqscore,lignos-etal-2023-improving}, an evaluation and validation toolkit for NER. The list of tokens for each mention was joined into a single string for embedding, and it was mapped to its entity type. For example, a mention sequence with labels \texttt{[\textquotesingle B-PER\textquotesingle, \textquotesingle I-PER\textquotesingle, \textquotesingle I-PER\textquotesingle]} was mapped to \texttt{PER} for analysis and plotting.

\begin{table*}[ht]
\small
\centering
\begin{tabular}{lcc}

    \toprule
    \textbf{Model} & \textbf{Parameters} & \textbf{Dimensions} \\
    \midrule
    Qwen/Qwen3-Embedding-0.6B & 0.6B & 1024\\
    Qwen/Qwen3-Embedding-4B & 4B & 2560\\
    Qwen/Qwen3-Embedding-8B & 8B & 4096\\
    \midrule
    tencent/KaLM-Embedding-Gemma3-12B-2511 & 11.77B & 3840 \\
    \midrule
    intfloat/multilingual-e5-large-instruct & 0.6B & 1024 \\
    \midrule
    sentence-transformers/all-MiniLM-L6-v2 & 22.7M & 384 \\
    \bottomrule
    
\end{tabular}
    \caption{Comparison of embedding model sizes (parameter count) and embedding dimensions}
    \label{ref:embedding-models}
\end{table*}

\subsection{Embedding Mentions}

We selected a series of freely available and self-hostable embedding models using the best scores on the Massive Multilingual Text Embedding Benchmark \citep[MMTEB,][]{enevoldsen2025mmtebmassivemultilingualtext}.\footnote{\href{https://huggingface.co/spaces/mteb/leaderboard}{huggingface.co/spaces/mteb/leaderboard}}
We also selected models based on foundational encoder models, such as SBERT \citep{reimers2019sentencebertsentenceembeddingsusing} and XLM-RoBERTa \citep{conneau2020unsupervisedcrosslingualrepresentationlearning}. These models vary in architectures, context size, and the dimensions of their output embeddings.

For embedding, we used Qwen's Qwen3 embedding model family \citep{qwen3embedding},\footnote{\href{https://huggingface.co/collections/Qwen/qwen3-embedding}{huggingface.co/collections/Qwen/qwen3-embedding}} Tencent's Gemma 3-based KaLM embedding model \citep{hu2025kalmembedding,zhao2025kalmembeddingv2},\footnote{\href{https://huggingface.co/tencent/KaLM-Embedding-Gemma3-12B-2511}{huggingface.co/tencent/KaLM-Embedding-Gemma3-12B-2511}} intfloat's XLM-RoBERTa-based Multilingual E5 Instruct \citep{wang2024multilingual},\footnote{\href{https://huggingface.co/intfloat/multilingual-e5-large-instruct}{huggingface.co/intfloat/multilingual-e5-large-instruct}} and the SBERT-based all-MiniLM-L6-v2.\footnote{\href{https://huggingface.co/sentence-transformers/all-MiniLM-L6-v2}{huggingface.co/sentence-transformers/all-MiniLM-L6-v2}}

Our implementation supports any embedding model that can be reached at an OpenAI API-compatible embedding endpoint. We downloaded all models from Hugging Face and self-hosted them with vLLM \citep{kwon2023efficient} to efficiently generate the embeddings and maintain a consistent embedding interface across models.

\subsection{Prompt Template} \label{app:prompt}

All of the embedding models, with the exception of all-MiniLM-L6-v2, are instruction-tuned and expect a prompt as part of the embedding input. To standardize this input parameter, we used the same prompt template for all models, including all-MiniLM-L6-v2. This template includes a prompt instruction to inform the model of the purpose of the task, the sentence containing the mention as context, and the mention itself separately. We provide our full prompt template in Appendix \ref{sec:prompts}.

\subsection{Dimension Reduction}

We reduced the dimensions of all embeddings before clustering and analysis to avoid the curse of dimensionality \citep{peng2025interpretingcursedimensionalitydistance}.
We first found the top-\textit{n} principal components of each embedding with \texttt{scikit-learn}'s \citep{scikit-learn} implementation of PCA. We then used UMAP to project the $n$-dimensional principal components into a lower-dimensional space using a variety of distance metrics, including Canberra \citep{lance1966computer}, Correlation (one minus Pearson correlation), Chebyshev, Cosine, Euclidean, Manhattan, and Minkowski \citep{HAN201239}, in addition to the Bray-Curtis dissimilarity \citep{RICOTTA2017201}.

\subsection{Silhouette Scores}

With the entity-type clusters generated from the dimension-reduced embeddings, the silhouette score for each mention is calculated. This score is a metric for evaluating clusters, where each point's silhouette score $s(i)$ is the difference between its average distance from points in the next-nearest entity-type cluster $b(i)$ and its average distance from points in its own cluster $a(i)$. This difference is divided by the max of either $a(i)$ or $b(i)$ to obtain the respective point's silhouette score. This normalizes silhouette scores in the range $[-1, 1]$. A higher score implies better clustering \citep{silscore_cluster}, and, as commonly interpreted, a score $s(i) > 0.7$ signals strong clustering, and a score $0.7 > s(i) > 0.5$ is reasonable. A score close to $0.0$ represents overlapping clustering, and a negative score means the mention is, on average, closer to another entity-type cluster than to its own.

\begin{equation}
\resizebox{\columnwidth}{!}{$
    \begin{aligned}
        a(i)&=\frac{1}{|C(i)|-1}\sum_{\substack{j\in C(i)\\j\neq i}}d(i,j),\quad
        b(i)=\min_{C\neq C(i)}\frac{1}{|C|}\sum_{j\in C}d(i,j),\\
        s(i)&=\frac{b(i)-a(i)}{\max\{a(i),b(i)\}},\quad
        S=\frac{1}{N}\sum_{i=1}^N s(i).
    \end{aligned}
    $}
\end{equation}

We used these silhouette scores to identify outlier mentions for analysis.

\section{Experiments}

We completed a comprehensive grid search across all models summarized in Table \ref{ref:embedding-models} for both of our experiments. Our first experiment identifies mentions in the original CoNLL-03 English test set that were later corrected in CoNLL\#, and the second identifies mentions in CoNLL\# that are corrections.

For each experiment, we evaluate the top-performing models and configurations, the relative performance of the three different-sized embedding models in the Qwen3 family, and the relative performance of all models and architectures.

\subsection{Identifying Mentions that Were Corrected}

We evaluate the performance of models at identifying how many of the top-five and top-10 of their outlier mentions were later corrected by CoNLL\#. For this experiment, we held the number of UMAP cluster neighbors constant at 100, and UMAP was fit in supervised mode using the original entity-type labels.
The hyperparameters for this experiment are summarized in Table \ref{ref:hyperparam-search1}. 

\begin{table}[t]
\small
\centering
\begin{tabularx}{\columnwidth}{lL}
\toprule
    \textbf{Hyperparameter} & \textbf{Values} \\
    \midrule
    PCA Components              & 50, 75, 100 \\
    Clustering Components       & 16, 32, 64 \\
    Distance Metric             & Bray-Curtis, Canberra, Chebyshev, Correlation, Cosine, Euclidean, Manhattan, Minkowski \\
    \bottomrule
\end{tabularx}
    \caption{Hyperparameters for the grid search to find the optimal configuration for each model to identify mentions that were corrected}
    \label{ref:hyperparam-search1}
\end{table}

\subsection{Identifying Mentions that Are Corrections}

We evaluate performance by comparing how many of the top-50 outlier mentions identified by the model are corrections. As before, we held the number of UMAP cluster neighbors constant at 100; however, we varied the PCA implementation across the original and kernel versions of PCA, in addition to Truncated SVD, as available in \texttt{scikit-learn}. We also varied the cluster learning with and without labels. 
The hyperparameters for this experiment are summarized in Table \ref{ref:hyperparam-search2}. 

\begin{table}[t]
\small
\centering
\begin{tabularx}{\columnwidth}{lL}
    \toprule
    \textbf{Hyperparameter} & \textbf{Values} \\
    \midrule
    PCA Implementation          & Original, Kernel, Truncated \\
    PCA Components              & 50, 75, 100 \\
    Clustering Components       & 16, 32, 64 \\
    Cluster Labels              & True, False \\
    Distance Metric             & Bray-Curtis, Canberra, Chebyshev, Correlation, Cosine, Euclidean, Manhattan, Minkowski \\
    \bottomrule
\end{tabularx}
    \caption{Hyperparameters for the grid search to find the optimal configuration for each model to identify mentions that are corrections}
    \label{ref:hyperparam-search2}
\end{table}

\begin{table*}[ht]
    \small
    \centering
    \begin{tabular}{lccccc}
        \toprule
        \textbf{Model} & \textbf{Metric} & \textbf{PCA Comp} & \textbf{Cluster Comp} & \textbf{Top-5} & \textbf{Top-10} \\
        \midrule
        Qwen3-Embedding-4B & Manhattan &  50 & 32 & 5 & 7 \\
        multilingual-e5-large-instruct & Manhattan & 50 & 32 & 5 & 5 \\
        multilingual-e5-large-instruct & Manhattan & 50 & 16 & 5 & 5 \\
        KaLM-Embedding-Gemma3-12B-2511 & Manhattan & 50 & 16 & 4 & 6 \\
        KaLM-Embedding-Gemma3-12B-2511 & Canberra  & 50 & 16 & 4 & 4 \\
        \bottomrule
    \end{tabular}
    \caption{Best-performing model configurations at identifying mentions that were later corrected}
    \label{tab:exp1-top-perf}
\end{table*}

\begin{table*}[ht]
\small
\centering
\begin{tabular}{lcccc}
    \toprule
    \textbf{Mention} & \textbf{Score} & \textbf{CoNLL-03} & \textbf{CoNLL\#} & \textbf{Corrected} \\
    \midrule
    Portsmouth     & -0.9270 & ORG  & LOC  & $\checkmark$ \\
    Oxford         & -0.9269 & ORG  & LOC  & $\checkmark$ \\
    DURBAN         & -0.9235 & LOC  & PER  & $\checkmark$ \\
    SANTIAGO       & -0.9218 & LOC  & PER  & $\checkmark$ \\
    DENVER         & -0.9139 & ORG  & MISC & $\checkmark$ \\
    GREEN BAY      & -0.9041 & ORG  & MISC & $\checkmark$ \\
    Lombardi Award & -0.9022 & MISC & MISC &  \\
    OHIO STATE     & -0.9021 & ORG  & MISC & $\checkmark$ \\
    LOMBARDI AWARD & -0.9018 & MISC & MISC &  \\
    AMERICAN       & -0.9015 & MISC & MISC &  \\
    \bottomrule
\end{tabular}
    \caption{Top-10 outliers as identified by the top-performing Qwen3-Embedding-4B model}
    \label{tab:exp1-top-10-outliers}
\end{table*}

\section{Results}

Our experiments provide insight into optimal dimension reduction ratios, model architectures, embedding sizes, hyperparameter configurations, and distance metrics.

\subsection{Identifying Mentions that Were Corrected}

We now report model and configuration performance on identifying mentions that were corrected in CoNLL\#.

\subsubsection{Top-Performing Models}

Among its top-five and top-10 outliers, our best-performing model correctly identified five and seven mentions, respectively, that were later corrected, as shown in Table \ref{tab:exp1-top-10-outliers}. The three mentions that were not correctly identified as later corrected are all MISC mentions. Three different models reported among the top-five scores, with four of the top-five scores using Manhattan distance when learning entity-type clusters with UMAP. For the fourth- and fifth-best runs, using the KaLM-Embedding-Gemma3-12B-2511 model, the hyperparameters only differed in their distance metric. Interestingly, Canberra can be interpreted as a weighted Manhattan distance, and for this model, it performed slightly worse than its unweighted Manhattan counterpart. These results are summarized in Table \ref{tab:exp1-top-perf}, and 2D and 3D t-SNE \citep{vandermaaten2008tsne} and UMAP projections are available in Appendix \ref{sec:proj_1}.\footnote{While the authors were not aware of this at the time of submission for review, Stephen Mayhew blogged about using 2D t-SNE projections of mention embeddings to help interpret tags and mentions from the CoNLL-03 English dataset. We refer the reader to his blog for more discussion: \href{https://mayhewsw.github.io/2022/01/30/conll-span-embeddings/}{mayhewsw.github.io/2022/01/30/conll-span-embeddings/}.}

\subsubsection{Qwen3 Embedding Model Family}

The three different Qwen3 embedding models provide an interesting opportunity to compare the relative performance of the different sizes of this model family on the same task and using the same grid search to identify the optimal model configurations. Table \ref{tab:exp1-qwen3fam} summarizes the Qwen3 scores for the first experiment.

\begin{table*}[htbp]
    \small
    \centering
    \begin{tabular}{lccccc}
        \toprule
        \textbf{Model} & \textbf{Metric} & \textbf{PCA Comp} & \textbf{Cluster Comp} & \textbf{Top-5} & \textbf{Top-10} \\
        \midrule
        Qwen3-Embedding-0.6B & Canberra & 50 & 32 & 4 & 4 \\
        Qwen3-Embedding-4B & Manhattan  & 50 & 32 & \textbf{5} & \textbf{7} \\
        Qwen3-Embedding-8B & Minkowski  & 50 & 16 & 4 & 6 \\
        \bottomrule
    \end{tabular}
    \caption{Performance of Qwen3 embedding family at identifying mentions that were later corrected}
    \label{tab:exp1-qwen3fam}
\end{table*}

Interestingly, the 4B model with 2560 embedding dimensions performed best among the Qwen3 embedding family, and was the best overall for this experiment.

This finding runs counter to the intuition that the largest model with the most embedding dimensions should be able to perform better than a smaller counterpart, as is often the case in MMTEB performance. However, with the dimension-reduced embeddings, the 4B model performed best. Additionally, the optimal configuration for each model used a different distance metric, though these metrics are related as the Manhattan distance used by the 4B model is a Minkowski distance where $p=1$. The 8B model performed best with the default UMAP Minkowski configuration where $p=2$. As noted above, the Canberra distance used by the 0.6B model can be interpreted as a weighted Manhattan distance. These results are summarized in Table \ref{tab:exp1-qwen3fam}.

\subsubsection{All Architectures}

We also evaluated the relative performance of each model family and architecture on this task, and the top score for each model is summarized in Table \ref{tab:exp1-all-arch}.

\begin{table*}[htbp]
    \small
    \centering
    \begin{tabular}{lccccc}
        \toprule
        \textbf{Model} & \textbf{Metric} & \textbf{PCA Comp} & \textbf{Cluster Comp} & \textbf{Top-5} & \textbf{Top-10} \\
        \midrule
        Qwen3-Embedding-4B & Manhattan  & 50 & 32 & 5 & 7 \\
        multilingual-e5-large-instruct & Manhattan & 50 & 32 & 5 & 5 \\
        KaLM-Embedding-Gemma3-12B-2511 & Manhattan & 50 & 16 & 4 & 6 \\
        Qwen3-Embedding-8B & Minkowski  & 50 & 16 & 4 & 6 \\
        Qwen3-Embedding-0.6B & Canberra & 50 & 32 &  4 & 4 \\
        all-MiniLM-L6-v2 & Manhattan & 50 & 16 & 3 & 3 \\
        \bottomrule
    \end{tabular}
    \caption{Performance of each embedding model family and architecture at identifying mentions that were later corrected}
    \label{tab:exp1-all-arch}
\end{table*}

Consistent with other models, the best configuration for all-MiniLM-L6-v2, the only remaining unreported model for this first experiment, also reported its best run using Manhattan distance. This result also follows the intuition that the smallest, non-instruction-tuned embedding model would perform worse relative to the other larger, instruction-tuned embedding models.

\subsection{Identifying Mentions that Are Corrections}

We now report model and configuration performance on identifying mentions that are corrections in CoNLL\#, which includes some corrections made in prior attempts to correct the CoNLL-03 English data.

\subsubsection{Top-Performing Models}

Unlike the results in the first experiment, the best-performing model for identifying mentions in CoNLL\# that are corrections is the small, non-instruction-tuned all-MiniLM-L6-v2. It reported all five of the top-five runs, and its top-scoring run correctly identified 32 corrected mentions among its top-50 outliers. Similar to experiment one, Canberra distance also performed well at this task, as well as Chebyshev. These results are summarized in Table \ref{tab:exp2-top-pef}, and 2D and 3D t-SNE and UMAP projections are available in Appendix \ref{sec:proj_2}.

\begin{table*}[ht]
    \small
    \centering
    \begin{tabular}{lcccccc}
        \toprule
        \textbf{Model} & \textbf{Metric} & \textbf{Labels} & \textbf{PCA Implementation} & \textbf{PCA Comp} & \textbf{Cluster Comp} & \textbf{Corrected} \\
        \midrule
        all-MiniLM-L6-v2 & Canberra & False & Original & 50 & 32 & 32 \\
        all-MiniLM-L6-v2 & Chebyshev & False & Truncated & 50 & 16 & 31 \\
        all-MiniLM-L6-v2 & Canberra & False & Kernel & 50 & 32 & 31 \\
        all-MiniLM-L6-v2 & Chebyshev & False & Original & 50 & 32 & 31 \\
        all-MiniLM-L6-v2 & Chebyshev & False & Original & 50 & 64 & 31 \\
        \bottomrule
    \end{tabular}
    \caption{Best-performing model configurations at identifying mentions that are corrections}
    \label{tab:exp2-top-pef}
\end{table*}

Table \ref{tab:exp2-outliers} summarizes the top-10 outliers identified by all-MiniLM-L6-v2. All are MISC mentions that were corrected from either LOC or O mentions in CoNLL\#. This pattern suggests that MISC is the noisiest of the labels in the CoNLL-03 ontology and surfaces a recurring pattern in annotation errors. While all of these mentions form a cluster given their similar or identical textual content, they are distant from the core MISC cluster. Notably, these MISC mentions have no context, as they are entire sentences in the CoNLL dataset and exist among the ticker-style sports scores present in the test set.  
 
\begin{table*}[ht]
\centering
\small
\begin{tabular}{lcccc}
    \toprule
    \textbf{Mention} & \textbf{Score} & \textbf{CoNLL-03} & \textbf{CoNLL\#} & \textbf{Corrected} \\
    \midrule
    ATLANTIC DIVISION & -0.2328 & LOC & MISC & $\checkmark$ \\
    ATLANTIC DIVISION & -0.2317 & LOC & MISC & $\checkmark$ \\
    PACIFIC DIVISION  & -0.2311 & LOC & MISC & $\checkmark$ \\
    PACIFIC DIVISION  & -0.2310 & LOC & MISC & $\checkmark$ \\
    CENTRAL DIVISION  & -0.2299 & O   & MISC & $\checkmark$ \\
    CENTRAL DIVISION  & -0.2288 & O   & MISC & $\checkmark$ \\
    CENTRAL DIVISION  & -0.2274 & O   & MISC & $\checkmark$ \\
    EASTERN DIVISION  & -0.2239 & O   & MISC & $\checkmark$ \\
    EASTERN DIVISION  & -0.2238 & O   & MISC & $\checkmark$ \\
    WESTERN DIVISION  & -0.2238 & O   & MISC & $\checkmark$ \\
    \bottomrule
\end{tabular}
    \caption{Top-10 outliers as identified by all-MiniLM-L6-v2}
    \label{tab:exp2-outliers}
\end{table*}

\subsubsection{Qwen3 Embedding Model Family}

As before, we compared the relative performance of the three sizes of Qwen3 embeddings. Unlike the first experiment, the largest model with 8B parameters outperformed the smaller models. It neared the performance of all-MiniLM-L6-v2, identifying 30 corrected mentions among its top-50 outliers. These results are summarized in Table \ref{tab:exp2-qwen3fam}.

The best configurations for all three Qwen models used Bray-Curtis. Bray-Curtis is a popular statistical metric in ecology and biology, and it quantifies the difference between two different samples. This metric differs from the classic or weighted Minkowski distance metrics that score best for other models.

\begin{table*}[htbp]
    \small
    \centering
    \begin{tabular}{lcccccc}
        \toprule
        \textbf{Model} & \textbf{Metric} & \textbf{Labels} & \textbf{PCAI} & \textbf{PCAC} & \textbf{Dim} & \textbf{Corrected} \\
        \midrule
        Qwen3-Embedding-0.6B & Bray-Curtis & False & Original & 75 & 16 & 12 \\
        Qwen3-Embedding-4B & Bray-Curtis & False & Kernel & 75 & 16 & 24 \\
        Qwen3-Embedding-8B & Bray-Curtis & False & Original & 50 & 16 & \textbf{30} \\
        \bottomrule
    \end{tabular}
    \caption{Performance of Qwen3 embedding family at identifying mentions that are corrections. Header labels represent the PCA implementation, PCA components, and UMAP output dimensions.}
    \label{tab:exp2-qwen3fam}
\end{table*}

\subsubsection{All Architectures}

These results show that the best-performing model overall is all-MiniLM-L6-v2, which is also the smallest of the models we evaluated. Conversely, KaLM-Embedding-Gemma3-12B-2511 is the largest of the models we evaluated, and while it boasts the strongest performance on MMTEB, it performed worse than all other models across any configuration for this second experiment.
It identified just five corrected mentions among its top-50 outliers. These results are summarized in Table \ref{tab:exp2-all-arch}.

\begin{table*}[htbp]
    \small
    \centering
    \begin{tabular}{lcccccc}
        \toprule
        \textbf{Model} & \textbf{Metric} & \textbf{Labels} & \textbf{PCA Impl} & \textbf{PCA Comp} & \textbf{Dim} & \textbf{Corr} \\
        \midrule
        all-MiniLM-L6-v2 & Canberra & False & Original & 50 & 32 & 32 \\
           Qwen3-Embedding-8B & Bray-Curtis & False & Original & 50 & 16 & 30 \\
        multilingual-e5-large-instruct & Chebyshev & False & Truncated & 50 & 32 & 28 \\
        Qwen3-Embedding-4B & Bray-Curtis & False & Kernel & 75 & 16 & 24 \\
        Qwen3-Embedding-0.6B & Bray-Curtis & False & Original & 75 & 16 & 12 \\
        KaLM-Embedding-Gemma3-12B-2511 & Bray-Curtis & False & Original & 75 & 32 & 5 \\
        \bottomrule
    \end{tabular}
    \caption{Performance of all architectures at identifying mentions that are corrections}
    \label{tab:exp2-all-arch}
\end{table*}

\section{Discussion}

This method provides insight into automated detection of annotation errors in NER, as well as the relative performance of model sizes and architectures in the clustering of mentions. It can also be useful in designing ontologies and creating datasets.

\subsection{Identifying Annotation Errors}

Our implementation lists the top-\textit{k} outlier mentions for each entity type in a dataset and overall. These outliers are useful for surfacing potential annotation errors for closer review without needing to review each mention in a dataset individually, and for evaluating a corrected dataset to ensure corrected mentions are consistent with existing annotations.

Treating CoNLL\# as the gold standard, our experiments show that our method can identify, among its top-five and top-10 outliers, five and seven labels that were corrected. Likewise, the same pipeline when applied to the gold CoNLL\# data can identify 32 mentions that are corrections among its top-50 outliers.

Our experiments also reveal that different model sizes and architectures perform differently on this task. In identifying mentions that were corrected, larger models showed superior performance using weighted and unweighted Minkowski distance metrics where $p=1$ or $p = 2$. However, at identifying corrected mentions, the smallest model, all-MiniLM-L6-v2 with only 22.7M parameters and embeddings with 384 dimensions, performed best. This finding makes it possible to use this method with limited computing resources, and even on just a CPU. Its top scores were also with Canberra and Chebyshev distance, while the large, instruction-tuned pooling models performed best with the Bray-Curtis dissimilarity metric at this task.

\subsection{Dataset Creation}

Dataset creation can be a time-consuming and burdensome process, especially in domain-specific, multilingual, or low-resourced settings, where finding domain experts or native speakers available for quality data annotation work can be difficult, and potentially expensive. Using the top-\textit{k} outlier mentions for each entity type during the annotation workflow can reveal errors and tough mentions. These tough mentions can also provide insight and data points for any labels that may be unclear or borderline, which can help improve and clarify annotation guidelines and the ontology.

Strategies, such as the \texttt{MATTER} lifecycle \citep{Pustejovsky2012NaturalLA} or some other workflow, exist for this process. These strategies include ontology creation and review, in addition to adjudication and annotation, as part of the overall dataset creation process. Data annotation tools, such as \texttt{brat} \citep{brat} and \texttt{Label Studio} \citep{label-studio}, among others, also exist to facilitate and streamline this process. Integrating our method as part of the workflow can reduce burden as it quickly surfaces the top-\textit{k} outliers for each label at any step. With this quantitative information and supporting visual projections, dataset authors can improve the quality of their annotated datasets and provide consistent feedback to annotators during the annotation process as part of a continuous integration workflow and without creating additional burdens for reviewers.

\subsection{MISC Mentions}

Being a catchall entity type, it follows that MISC mentions are the noisiest and least semantically coherent. The three top-10 outliers in the best first-experiment run that were not corrected in CoNLL\# were all labeled MISC, and our second experiment shows that among the top-10 outlier mentions identified by the top-performing all-MiniLM-L6-v2 model, all were very similar, and sometimes identical, MISC mentions. All were corrected labels as well. This suggests that MISC mentions were indeed the noisiest and least coherent, and that there is a recurring pattern of annotation errors for this entity type.

Our method can quickly surface all outlier MISC mentions, report silhouette scores for all their mentions for comparison, reveal their relative coherence given the MISC type's catchall definition, and quantitatively show the relative value of MISC in an ontology. Our method can help ontology designers decide if it is better to split MISC into other entity types, or to drop it altogether.  

\section{Future Work and Conclusion}

We show that using silhouette scores and dimension-reduced embeddings to evaluate ontologies and datasets can automatically identify annotation errors in original datasets and corrected mentions in updated datasets. To facilitate such future work, we release the \texttt{nercluster} utility under a permissive open-source license.

Future work can extend this approach and the \texttt{nercluster} utility to other NLP domains that use labeled data. It is also possible to extend the two-stage dimension reduction to unlabeled data, such as that used to train LLMs, in order to analyze the semantic distribution of the training data, and to help ensure it is balanced and not biased to any domain or topic. The approach can also be applied for analysis in any of the numerous domains that use embeddings, such as dense information retrieval.  

\section*{Limitations}

With dimension reduction using PCA and UMAP, there is inherently some amount of information loss. Depending on the task or embedding size, that may be undesirable and would limit the applicability of our method.

Due to the limited public availability of previously corrected NER datasets, we were forced to confine our experiments to English data.

Our reported configurations were selected with the same English test-set corrections on which they are evaluated. In the first experiment, UMAP is fit with the entity-type labels. Agreement with CoNLL\# corrections is our evaluation proxy, and it does not independently establish annotation error.

Modern language models are often trained on large and diverse corpora, with popular encoding models trained on 100 languages \citep{conneau2020unsupervisedcrosslingualrepresentationlearning} and some modern LLMs with pretrained support for over 140 languages \citep{gemmateam2025gemma3technicalreport,gemma3blog2025}. The issue of low-resourced languages, however, remains. This clustering analysis is ultimately reliant on the performance of embedding models to generate the embeddings that are used for the silhouette score analysis. If the encoding model does not perform well or understand a low-resourced language corpus, the performance of this approach may be less reliable.

Likewise, embedding models and LLMs alike inherit the biases of their training data, and that can also impact the usefulness of their generated embeddings at this task. 

\section*{Acknowledgments}
Constantine Lignos was partially supported by the grant \emph{Improving Relevance and Recovery by Extracting Latent Query Structure} from eBay to Brandeis University.

\bibliography{references}

\appendix

\section{Appendix}
\label{sec:appendix}

\subsection{Prompts}
\label{sec:prompts}
\begin{verbatim}
PROMPT: Embed the following for use
in clustering analysis with dimension 
reduction
### Context
{context}

### Mention
{mention}
\end{verbatim}

In this template, ``context'' represents the entire sentence that contains the mention, and ``mention'' represents the mention itself.

\clearpage

\begin{figure*}[ht!]
\subsection{Projections of Mentions that Were Corrected}
\label{sec:proj_1}
     \centering
     \begin{subfigure}{0.45\textwidth}
         \centering
         \includegraphics[width=\linewidth]{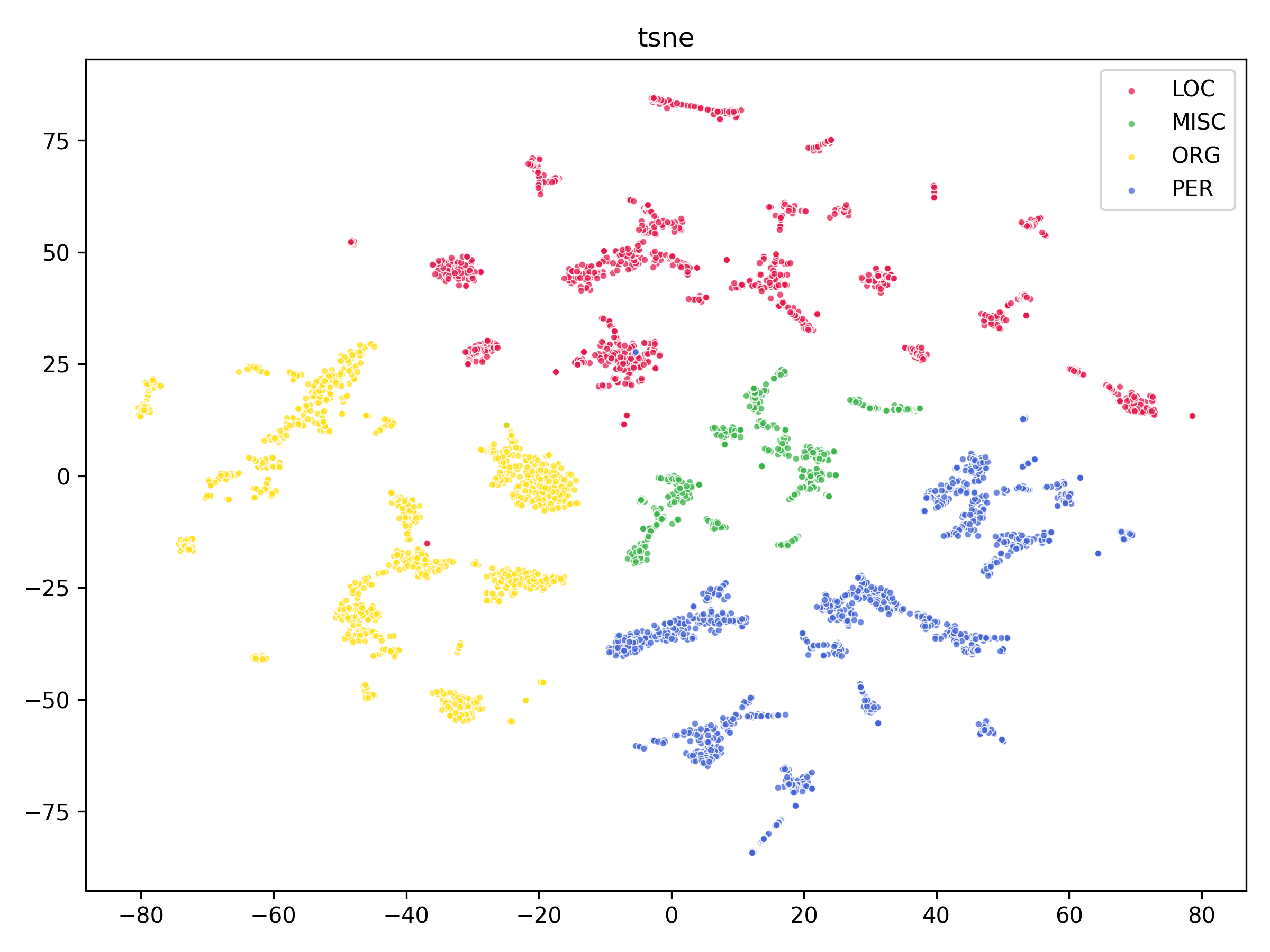}
         \caption{t-SNE (2D)}
     \end{subfigure}
      \begin{subfigure}{0.45\textwidth}
         \centering
         \includegraphics[width=\linewidth]{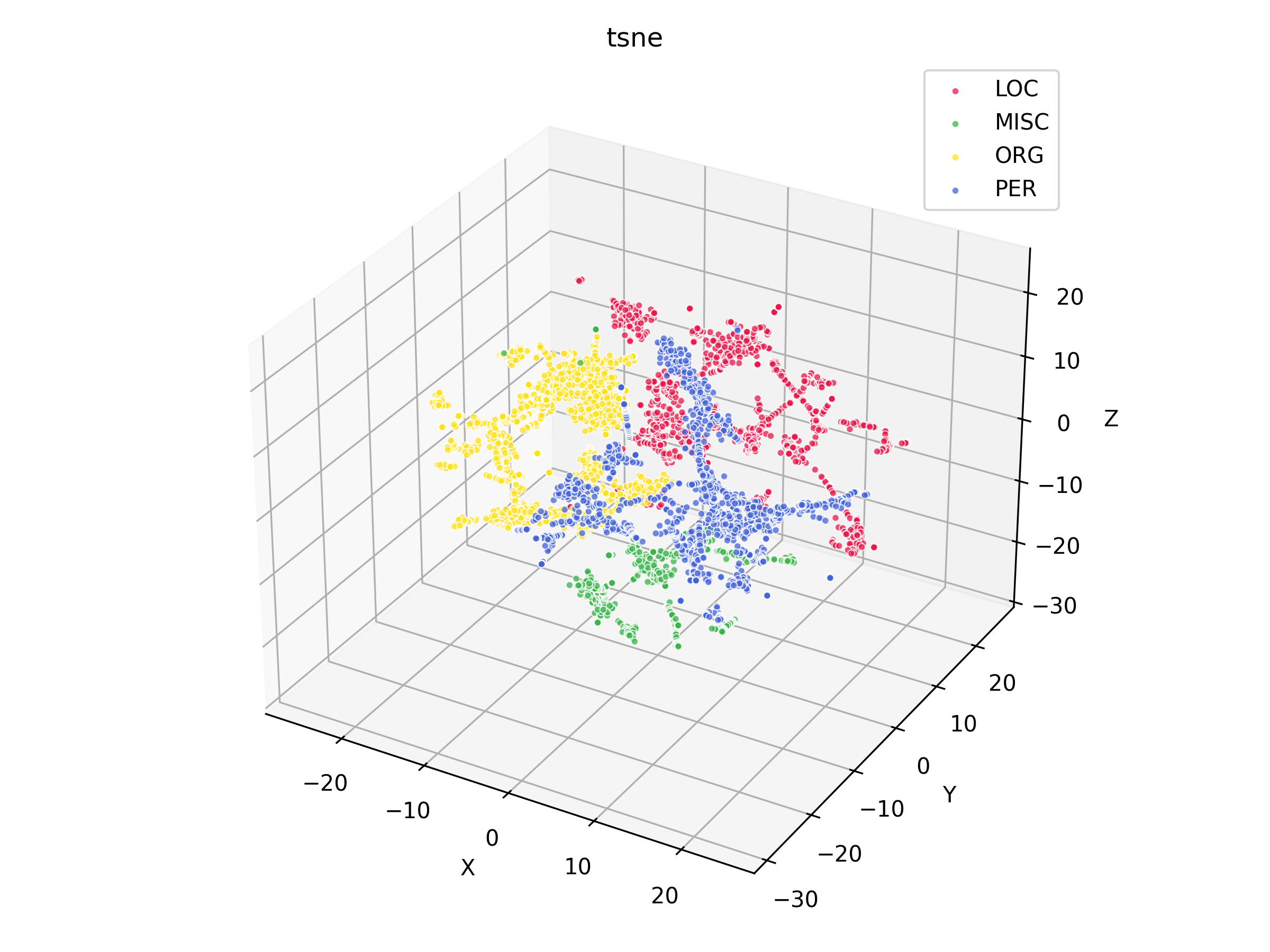}
         \caption{t-SNE (3D)}
     \end{subfigure}
     \begin{subfigure}{0.45\textwidth}
         \centering
         \includegraphics[width=\linewidth]{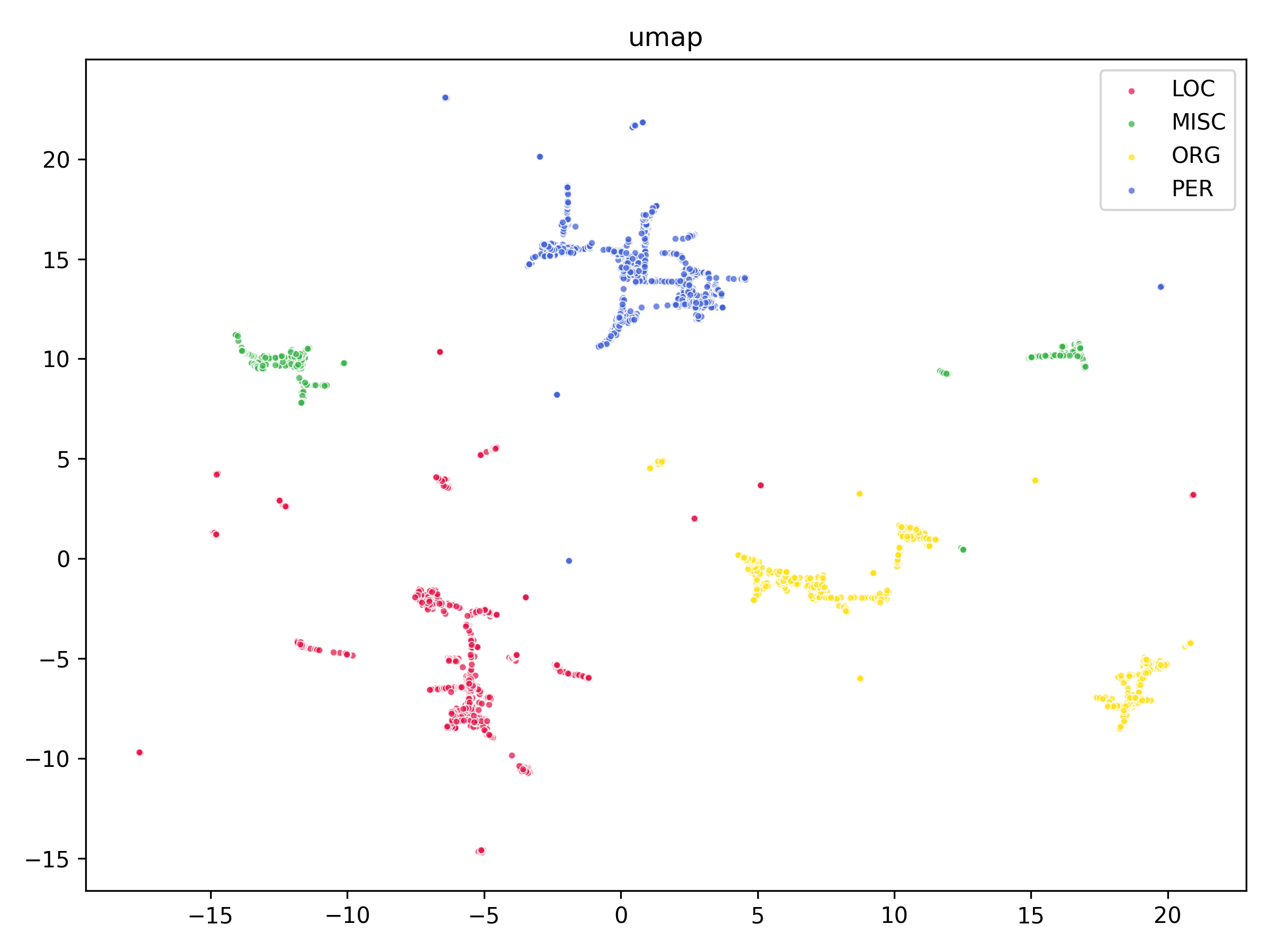}
         \caption{UMAP (2D)}
     \end{subfigure}
      \begin{subfigure}{0.45\textwidth}
         \centering
         \includegraphics[width=\linewidth]{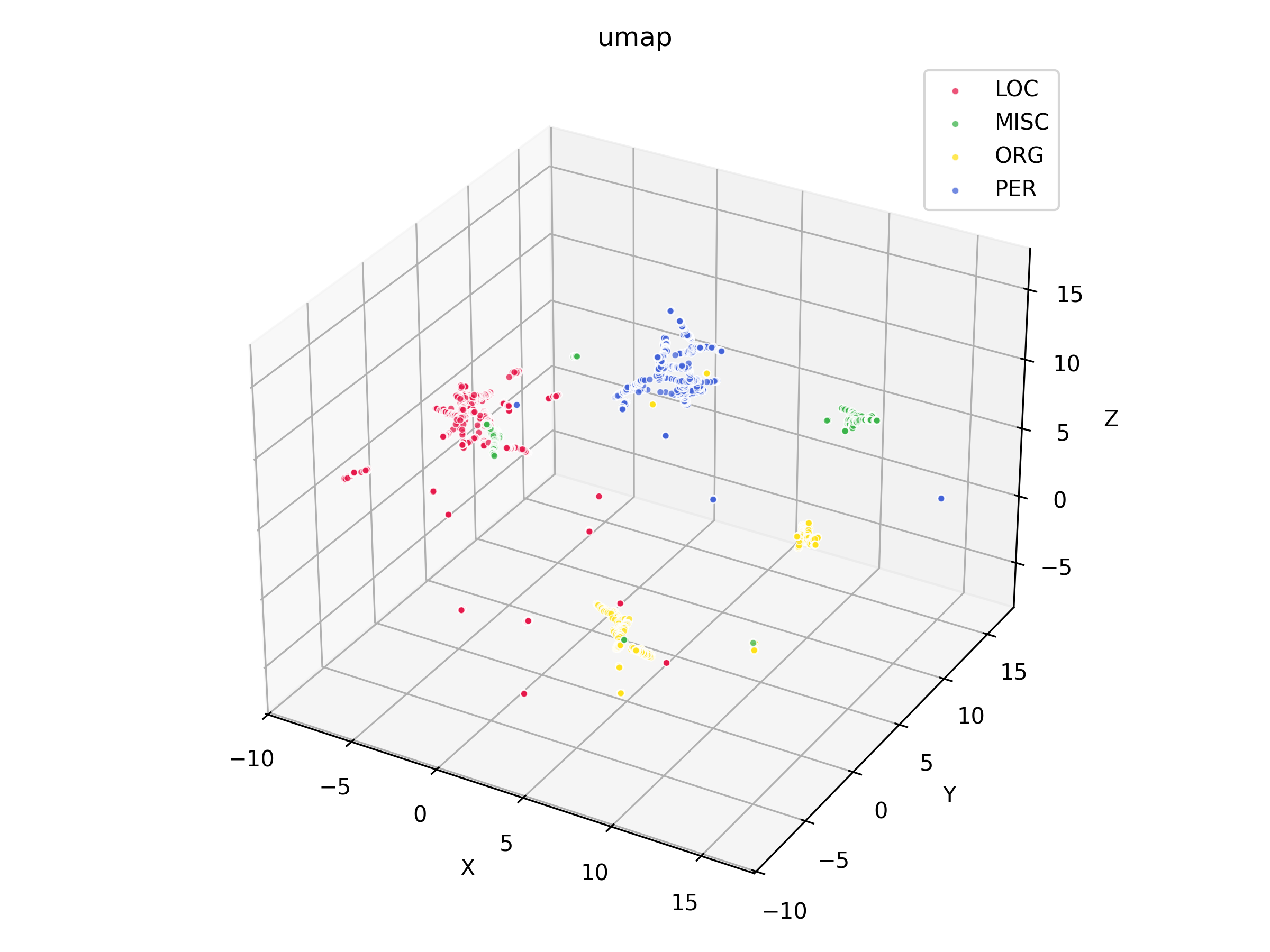}
         \caption{UMAP (3D)}
     \end{subfigure}
     \caption{t-SNE and UMAP projections in 2D and 3D for the best-performing run with Qwen3-Embedding-4B at identifying mentions that were corrected}
     \label{fig:exp1-proj}
\end{figure*}

\clearpage

\begin{figure*}[ht!]
\subsection{Projections of Mentions that Are Corrections}
\label{sec:proj_2}
     \centering
     \begin{subfigure}{0.45\textwidth}
         \centering
         \includegraphics[width=\linewidth]{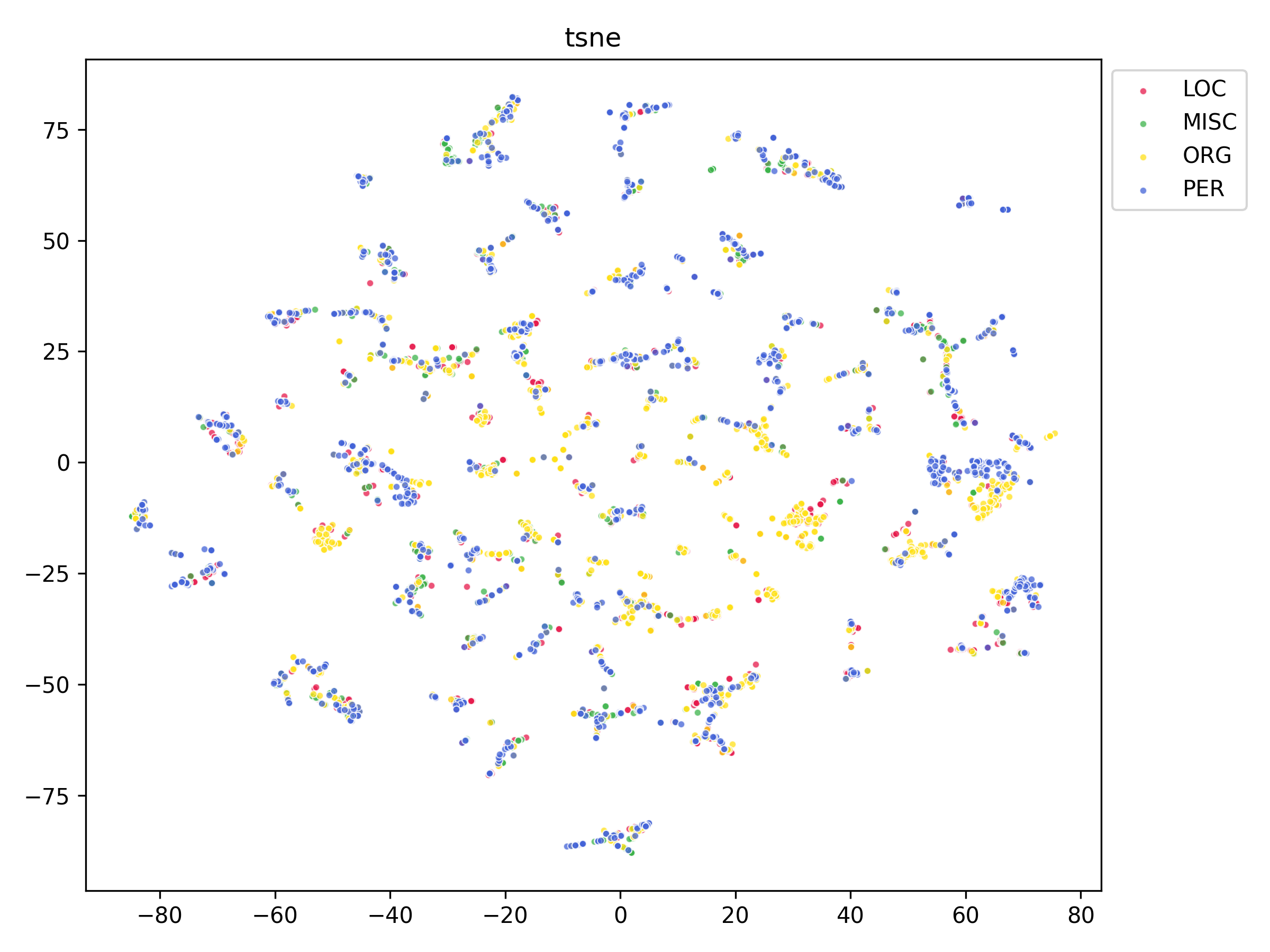}
         \caption{t-SNE (2D)}
     \end{subfigure}
      \begin{subfigure}{0.45\textwidth}
         \centering
         \includegraphics[width=\linewidth]{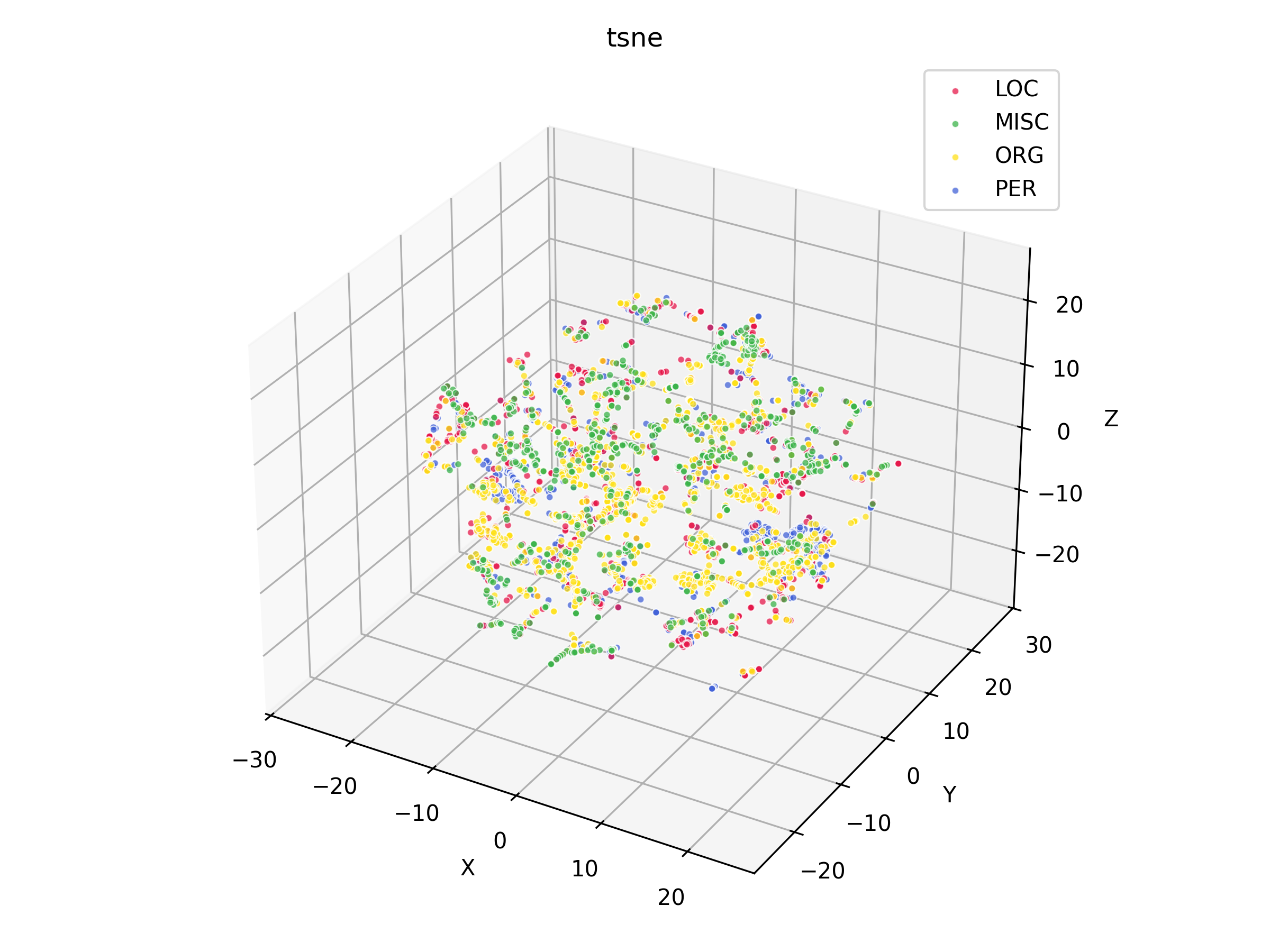}
         \caption{t-SNE (3D)}
     \end{subfigure}
     \begin{subfigure}{0.45\textwidth}
         \centering
         \includegraphics[width=\linewidth]{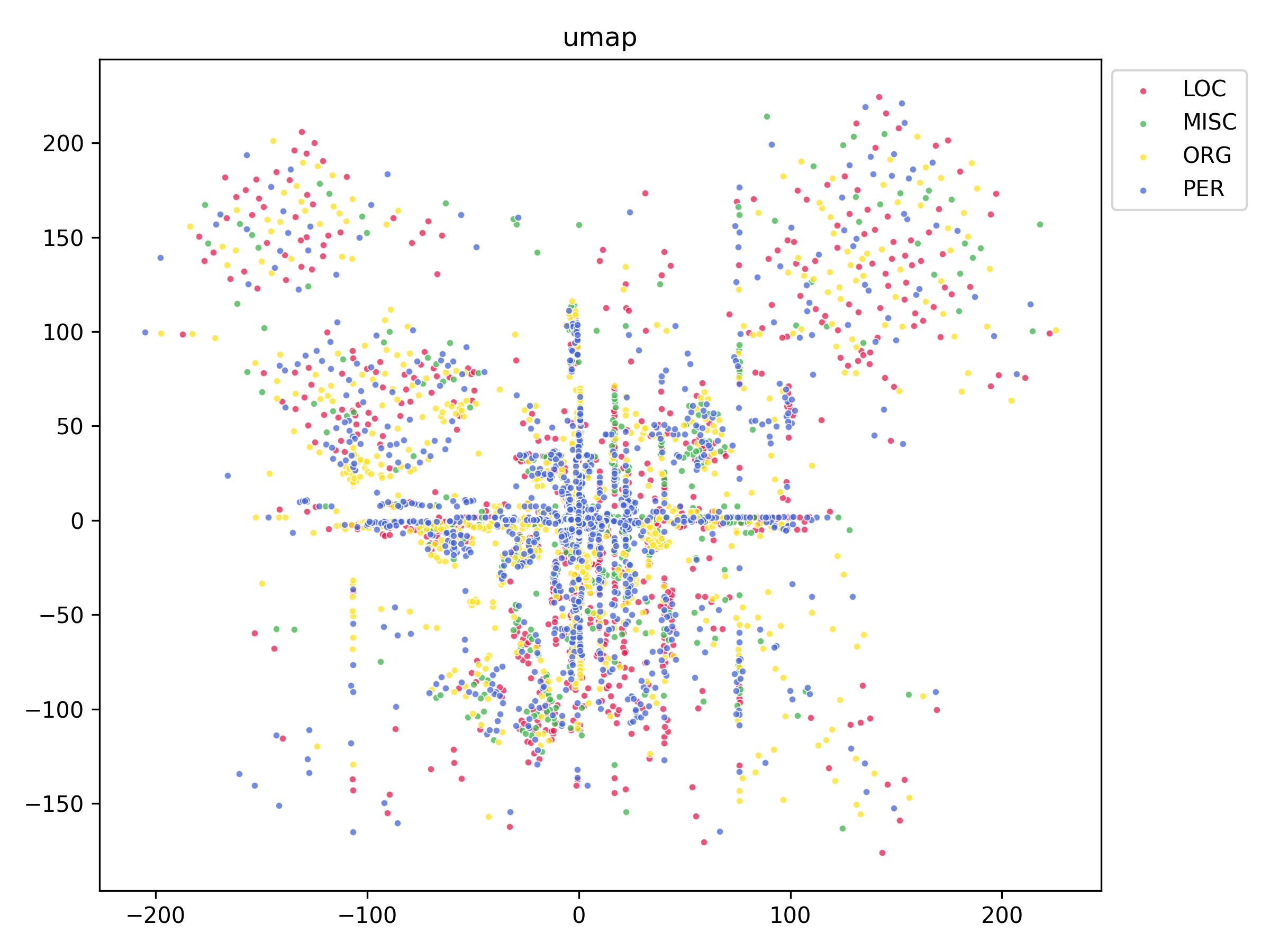}
         \caption{UMAP (2D)}
     \end{subfigure}
      \begin{subfigure}{0.45\textwidth}
         \centering
         \includegraphics[width=\linewidth]{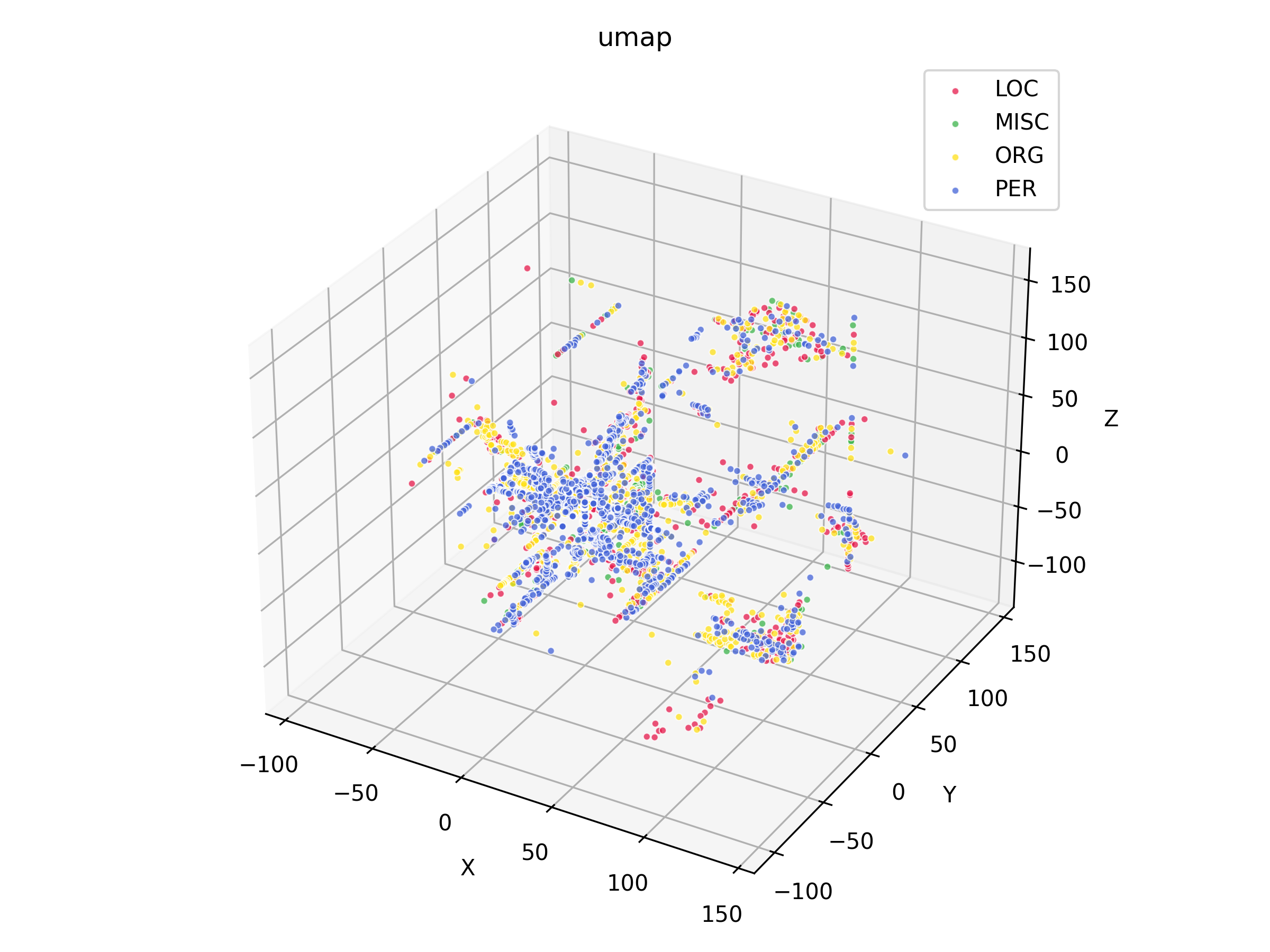}
         \caption{UMAP (3D)}
     \end{subfigure}
     \caption{t-SNE and UMAP projections in 2D and 3D for the best-performing run with all-MiniLM-L6-v2 at identifying mentions that are corrections}
     \label{fig:exp2-proj}
\end{figure*}

\end{document}